# Enhanced-Dynamic Evolving Neuro-Fuzzy Inference System (E-DENFIS) With Self-Adaptive Threshold for MPPT Control System

**Floyd L. Mabiala[2], Atanda Raji [3], Mohamed T.E. Kahn[1,3] and Clement N. Nyirenda[2,4]**

[1]Energy Institute, Cape Town 7535, South Africa
[2]Department of Computer Science, University of the Western Cape, Cape Town 7535, South Africa
[3]Electrical, Electronic and Computer Engineering, Cape Peninsula University of Technology, Cape Town 7535, South Africa
[4]eResearch Office, University of the Western Cape, Cape Town 7535, South Africa

Corresponding author: Floyd L. Mabiala (e-mail: 3755563@myuwc.ac.za)

**Abstract -**

This paper presents an Enhanced Dynamic Evolving Neuro-Fuzzy Inference System (E-DENFIS) for maximum power point tracking (MPPT) in variable-speed permanent magnet synchronous generator (PMSG)-based wind energy conversion systems under deterministic, gust, and stochastic wind conditions. The proposed framework addresses key limitations of standard DENFIS through three structural enhancements: a self-adaptive thresholding mechanism to regulate fuzzy-rule evolution, a pre-initialized rule base to facilitate online adaptation, and an adaptive rule-merging strategy to minimize redundancy while preserving model compactness. The proposed controller was implemented and evaluated in MATLAB/Simulink against standard ANN, ANFIS, and Standard DENFIS controllers under identical simulation conditions. Transient-response analysis demonstrated a settling time of 0.072 s and an undershoot of 8.27%, indicating improved recovery dynamics, although this was accompanied by a higher initial overshoot of 44.18%. Furthermore, E-DENFIS achieved the lowest integral absolute error (IAE = 0.0463), integral time-weighted absolute error (ITAE = 0.00124), and steady-state root mean square error (RMSE = 0.0119) among the evaluated controllers. Relative to the Standard controller, the proposed method reduced ITAE by approximately 84%, while its computational cost per iteration was approximately 84% lower than that of ANFIS. Overall, the results demonstrate that the integration of adaptive rule evolution, prior rule initialization, and rule-base optimization enhances tracking accuracy and transient recovery while maintaining competitive computational efficiency. These findings establish the potential of E-DENFIS as an effective adaptive control strategy for MPPT in PMSG-based wind energy conversion systems.

# 1. Introduction

Data stream processing is essential in many real-time applications, including network traffic monitoring, stock market forecasting, cybersecurity, autonomous driving, video surveillance, power system control, and load forecasting [1]. The continuous arrival of data, stochastic distributions, limited storage, and incomplete historical information create significant challenges for real-time learning and decision-making. In wind energy conversion systems (WECSs), the stochastic nature of wind speed requires data-driven control strategies capable of maximizing energy extraction under continuously changing conditions [2,3]. However, the nonlinear, nonstationary, and uncertain characteristics of wind make maximum power point tracking (MPPT) a challenging control problem. To address these challenges, extensive research has focused on intelligent control and estimation techniques for WECSs. ANFIS-based approaches have been widely adopted for nonlinear modeling, wind-speed estimation, and MPPT control [4,5], while neural-network-based methods have been combined with optimal torque control to improve energy capture [6,7]. Advanced nonlinear controllers, particularly sliding mode control (SMC) and its variants, have also been investigated to improve robustness against disturbances and parameter variations [8–10]. In addition, hybrid frameworks integrating ANFIS with recurrent neural networks, adaptive dynamic programming, Kalman filtering, wavelet neural networks, and metaheuristic optimization methods have demonstrated improved forecasting and control performance [11–14]. Although these approaches enhance adaptability and accuracy, they often increase computational complexity, tuning requirements, and implementation costs. Meanwhile, sensorless estimation techniques, FPGA-based controllers, and hardware co-simulation platforms have been explored to support real-time implementation [15]. Despite these advances, important challenges remain. Many intelligent controllers rely on fixed parameters and offline training, limiting their ability to adapt to changing operating conditions and long-term system evolution [4–7,9,10]. Furthermore, increasing model complexity can hinder real-time deployment under highly stochastic wind conditions. These limitations have motivated growing interest in evolving fuzzy systems (EFSs), which continuously self-organize and update their structure and parameters from streaming data [9,10].

Evolving neuro-fuzzy systems have been successfully applied to prediction, identification, and control problems because of their ability to handle nonlinear, uncertain, and nonstationary processes [2,3,16,17]. Unlike conventional fuzzy systems that rely on static rule bases, EFSs dynamically construct and refine their knowledge representation as new data become available. This capability makes them particularly attractive for WECS applications, where operating conditions continuously change and previously learned knowledge may become obsolete. Among EFS approaches, the Dynamic Evolving Neural-Fuzzy Inference System (DENFIS) [18] is promising with its framework for adaptive online learning. DENFIS employs the Evolving Clustering Method (ECM) to incrementally generate and update Takagi-Sugeno fuzzy rules directly from streaming data, eliminating the need for extensive offline training [16,17]. Consequently, it provides the adaptability required to accommodate changing system dynamics while maintaining an interpretable fuzzy-rule representation. However, despite its advantages, in *our previous work in* [2] DENFIS algorithm was reported to retain a few limitations that directly affect its suitability for real-time MPPT control in WECS applications.

First, the ECM relies on a fixed clustering threshold that determines whether incoming data should create a new rule or be assimilated into an existing cluster. Because this threshold remains constant throughout operation, the rule-evolution process cannot adapt to changes in data distribution, operating conditions, or model performance. As a result, the controller may produce either an insufficient number of rules, leading to underfitting, or an excessive number of rules, resulting in unnecessary model complexity; Second, DENFIS begins operation with an empty rule base and therefore possesses no prior knowledge of the system at initialization. Consequently, both the antecedent and consequent parts of the fuzzy rules must be constructed entirely online. During this initial learning period, computational resources are devoted primarily to rule generation and parameter adaptation, introducing a transient phase before an adequate control structure is established; Third, the DENFIS framework used does not include a rule-merging mechanism. As online learning progresses, multiple rules may evolve to represent similar operating regions. The accumulation of such redundant rules increases inference complexity, enlarges the rule base, and reduces model interpretability without necessarily improving control performance. Recent developments in evolving fuzzy systems have demonstrated that adaptive *thresholding*, *pre-initializing the rule base, online rule simplification*, and *self-organizing clustering* mechanisms can significantly improve learning efficiency and model compactness [16,17,19]. Self-adaptive threshold schemes with a few initial rules have shown promise for regulating rule evolution according to data characteristics and prediction performance, thereby improving the balance between underfitting and overfitting [18,20]. Similarly, rule merging and pruning techniques have proven effective in controlling rule-base growth, while evolving clustering and online neuro-fuzzy identification methods have provided efficient mechanisms for continuous adaptation in dynamic environments [18,21]. These developments suggest considerable potential for enhancing the original DENFIS framework through targeted improvements to its rule-generation, initialization, and complexity-management mechanisms. Therefore, this paper proposes an Enhanced DENFIS (E-DENFIS) for MPPT control of variable-speed WECSs. The proposed architecture extends the original DENFIS formulation through self-adaptive rule evolution, improved initialization, and rule base simplification while preserving the online learning capability that distinguishes DENFIS from standard neuro-fuzzy approaches.

## Main Contributions

The main contributions of this study are summarized as follows:

- ***Distance-based self-adaptive threshold mechanism:*** A statistical threshold adaptation mechanism is introduced to replace the fixed ECM distance threshold. The threshold evolves according to the exponentially weighted mean and deviation of the nearest-rule distance, enabling adaptive rule generation in response to changes in the input-space distribution without relying on a predefined constant threshold.
- ***Pre-initialized evolving rule base:*** Instead of starting from an empty rule base, the proposed E-DENFIS is initialized with a small set of predefined fuzzy rules representing the initial operating region. This allows online learning to refine an already functional model, reducing the initial adaptation period and improving controller responsiveness during early-stage operation.
- ***Adaptive rule-merging strategy:*** An adaptive rule-merging strategy is incorporated to identify and combine similar fuzzy rules during online operation. This reduces redundancy, improves model interpretability, and limits unnecessary rule-base growth while preserving system knowledge.
- ***E-DENFIS-based MPPT framework for WECS:*** The enhanced evolving neuro-fuzzy architecture is integrated into a PMSG-based WECS for MPPT. Its performance is investigated under deterministic and stochastic wind conditions to assess the effects of adaptive thresholding, rule initialization, and rule merging on tracking accuracy, dynamic response, and rule-base evolution.

- ***Comprehensive comparative evaluation:*** The proposed controller is evaluated against standard DENFIS, ANN, and ANFIS approaches using MPPT tracking performance, and computational metrics. This provides a systematic assessment of the proposed enhancements in terms of tracking accuracy, dynamic performance, rule-base compactness, and computational efficiency.

## 2. Related Work

ANN- and ANFIS-based MPPT approaches have been widely applied in WECSs because of their strong nonlinear modeling and learning capabilities [12–14]. Hybrid frameworks combining ANFIS with adaptive dynamic programming, recurrent neural networks, Kalman filtering, wavelet neural networks, and optimization algorithms have further improved forecasting and control performance under varying wind conditions [12,14,15]. However, these methods generally rely on fixed structures and offline training, limiting their ability to adapt to changing operating conditions.

To tackle these limitations, Evolving Fuzzy Systems (EFSs) were developed to enable continuous online adaptation. DENFIS introduced dynamic rule generation and updating through evolving clustering, demonstrating effective learning in nonstationary environments and later showing promising MPPT performance in PMSG-based WECSs [2,22]. Subsequent studies enhanced EFS performance through adaptive thresholding, rule evolution, merging, pruning, and evolving clustering techniques, improving both learning accuracy and rule-base efficiency [18,19,21,23]. As summarized in Table 1, adaptive thresholding, incremental rule evolution, and rule-base complexity management are the key mechanisms that enhance online learning performance [16,17,20,24]. Nevertheless, challenges remain, including initial adaptation delays caused by empty rule-base initialization and the limited incorporation of adaptive thresholding and rule-merging strategies within DENFIS-based MPPT controllers [18,19]. These gaps motivate the proposed enhanced DENFIS framework, which integrates self-adaptive thresholding, pre-initialized rule evolution, and adaptive rule merging for improved MPPT operation under stochastic wind conditions. Table 1 reports and compares existing evolving fuzzy and intelligent learning approaches.

**Table 1**. Comparison of Existing Evolving Fuzzy and Intelligent Learning Approaches

| Ref. | Method | Adaptive Theta | Rule Gen | Rule Merge | Rule Prune | Pre-Initialize Rules | Application | Limitation |
|---|---|---|---|---|---|---|---|---|
| [12] | ANFIS-Based Wind Speed Estimator and Near-Optimal MPPT Controller | ✗ | ✗ | ✗ | ✗ | ✓ | MPPT Control | High architectural complexity due to ANFIS, RNN, & ADP integration |
| [2] | DENFIS-Based MPPT Controller | ✗ | ✓ | ✗ | ✓ | ✗ | MPPT Control | Fixed clustering threshold & no rule merging mechanism |
| [13] | Hybrid ANFIS-RKF-WNN | ✗ | ✗ | ✗ | ✗ | ✓ | Wind Power Forecasting | High computational complexity & extensive optimization requirements |
| [14] | CFO-ANFIS MPPT Controller | ✗ | ✗ | ✗ | ✗ | ✓ | MPPT Control | Optimization overhead & scalability concerns |
| [15] | TS-ANFIS MPPT with Sensor-less | ✗ | ✗ | ✗ | ✗ | ✓ | MPPT Control | Performance sensitive to initialization & parameter tuning |
| | Wind Speed Estimation | | | | | | | |
| [22] | DENFIS | ✗ | ✓ | ✗ | ✗ | ✗ | Time-Series Prediction | Dependence on fixed rule-generation threshold |
| [19] | EFS-SLAT | ✓ | ✓ | ✗ | ✗ | ✗ | Data Stream Learning | Relies mainly on training-error information for threshold adaptation |
| [18] | SEFS | ✓ | ✓ | ✓ | ✗ | ✗ | Data Stream Learning | No rule-pruning mechanism and incomplete autonomous parameter adaptation |
| [21] | SEFIDLC | ✓ | ✓ | ✓ | ✓ | ✗ | Nonlinear Control | Slow initial learning & challenges in high-dimensional systems |
| [23] | DEFS | ✓ | ✓ | ✓ | ✓ | ✗ | Streaming Data Prediction | Performance may degrade under highly dynamic environments |
| [25] | Uncertainty-Informed Dynamic Threshold (UDT) | ✓ | N/A | N/A | N/A | N/A | Anomaly Detection | Limited evolving fuzzy mechanism |
| [20] | Evolving Neuro-Fuzzy Identification with FRLS | ✗ | ✓ | ✗ | ✗ | ✗ | System Identification | Performance depends on clustering criteria & theta selection |
| [26] | MGCM-EFS | ✓ | ✓ | ✗ | ✓ | ✗ | Wind Power Forecasting | Increased architectural complexity, multiple adaptive mechanisms |
| [24] | Dynamically Evolving Clustering (DEC) | ✗ | ✓ | ✗ | Implicit | N/A | Clustering / Model Identification | Requires appropriate cluster-radius selection |
| Proposed | **Enhanced DENFIS with Adaptive Theta, Rule Initialization, and Rule Merging** | ✓ | ✓ | ✓ | ✓ | ✓ | MPPT Control | Addresses fixed threshold, empty initialization, & rule redundancy limitations of DENFIS |

# 3. Overview of the Modeling of PMSG-WECS

**(1) Mathematical model of the wind turbine:** The amount of power generated by the wind turbine (WT) is given by [27,28]:

$$P_{Turbine} = C_p(\lambda, \beta) * P_{wind} = \frac{1}{2} \rho \pi r^2 C_p (\lambda, \beta) * v_W^3 \qquad (1)$$

where $\rho$, is the air density, and $A = \pi r^2$ is the swept area of the wind turbine rotor. Here, $r$ is the radius of the wind turbine rotor, wind velocity $(v_w)$ [29].

$$\lambda = \frac{\omega_m * r}{v_W} \qquad (2)$$

Where $\omega_m$, $\beta$, $C_p$ and $\lambda$ are angular speed, blade pitch angle, power coefficient and tip speed ratio. Each $\beta$, corresponds to $\lambda r$ for which $Cp$ is at its maximum; and $C_p(\lambda, \beta)$. can be approximated as in [30]:

$$C_p(\lambda, \beta) = 0.22 \left( \frac{116}{\lambda_i} - 0.4\beta - 5 \right) exp \left( -\frac{12.5}{\lambda_i} \right) \tag{3}$$

$$\frac{1}{\lambda_i} = \frac{1}{\lambda + 0.08\,\beta} - \frac{0.035}{1 + \beta^3} \tag{4}$$

The mechanical power generated by a wind turbine can be regulated within a specific wind speed operating range, commonly divided into four regions, spanning from the cut-in to the cut-out wind speed [31,32].

**(2) Mathematical model PMSG:** The PMSG includes a permanent magnet rather than an excitation winding, which results in a smaller pole pitch and compatibility with low-speed applications. The (d-q) axis stator voltages, denoted by $V_{dm}$ and $V_{qm}$, respectively, can be expressed as [27,28,33].

$$V_{dm} = -R_s i_{dm} - \lambda_d + \omega_e \psi_{qm} \tag{5}$$

$$V_{qm} = -R_s i_{qm} + \lambda_q - \omega_e \psi_{dm}, \tag{6}$$

and the voltage $\lambda_d$ and $\lambda_q$ across the (d-q axis) inductor is proportional to the time rate of change and the flux components are given as:

$$\psi_{dm} = L_d i_{dm} + \psi_f \tag{7}$$

$$\psi_{qm} = L_d i_{qm}, \tag{8}$$

where $R_s$, $i_{dm}$, $i_{qm}$, $\omega_e$ are the stator winding resistance, d- and q-axis stator currents, electromagnetic speed, respectively; $\psi_f$ $L_q$ and $L_q$ are the rotor flux linkage, (d-q) axis stator inductances. The electromagnetic torque generated $(T_e)$ from the PMSG can be expressed as:

$$T_e = \frac{3}{2} n_p [\psi_f i_{qm} - i_{dm} i_{qm} (L_d - L_q)] \tag{9}$$

And the motion’s Eq of the mechanical systems where the derivative of $\omega_r$ for can be given as:

$$\frac{d}{dt} \omega_r = \frac{1}{J} (T_e - F\omega_r - T_m) \tag{10}$$

Where $n_p$, $F$, $\omega_r$, $J$, *and* $T_m$ *are* number of pole pairs, viscous friction, rotor speed, moment of inertia and the shaft mechanical torque respectively.

# 4. Proposed methodology

In this section, we introduce the proposed E-DENFIS model. First, we outline the overall framework as shown in Fig 1. E-DENFIS, then elaborates on the online adaptive rule generation and merging, and finally, the complete pseudo-algorithm is presented.

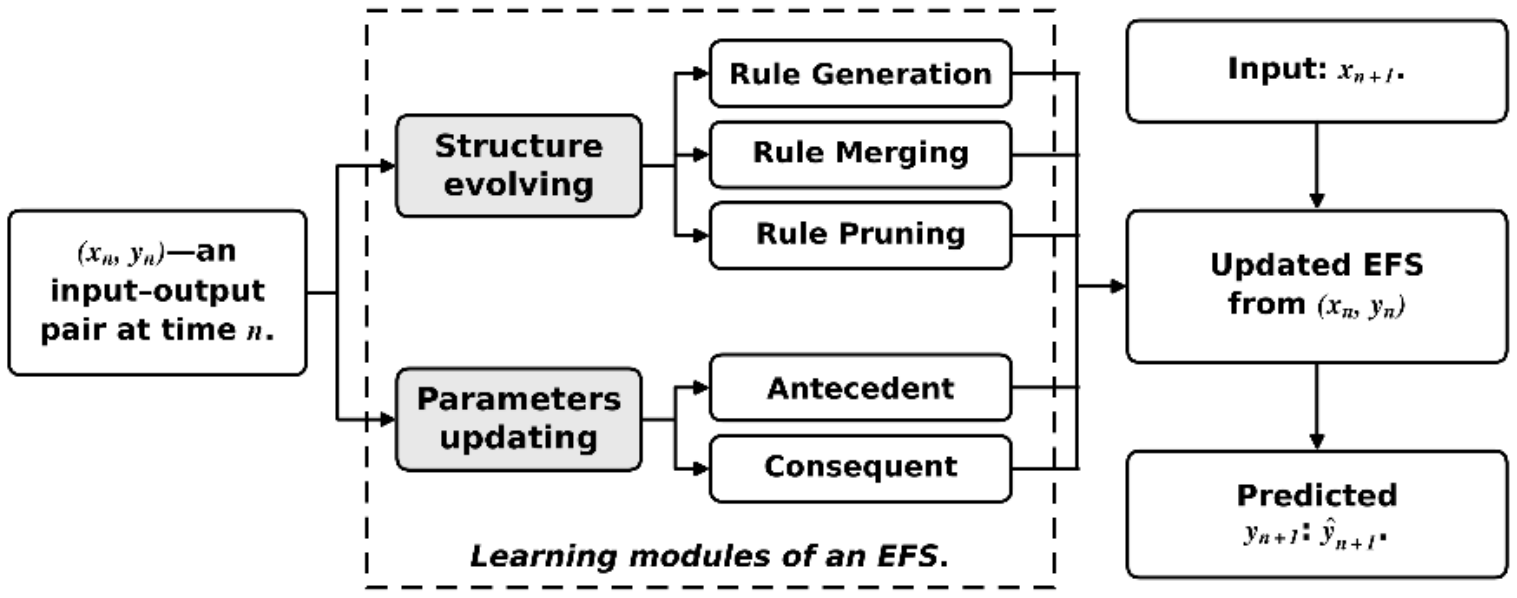

**Figure 1:** General framework of E-DENFIS learning model [19]

## 4.1. Initialization

The evolving fuzzy system is initialized using a compact set of rules derived from offline testing to capture the nominal operating region. Let the initial rule-base be: $R(0) = \{R_0, R_1 \ldots R_{m_0}\}$, with $m_0$ the initial number of rules and $m_0 \ll m_{max}$. Each initial rule is represented by $R_i(0) = \{c_{i0}, \sigma_{i0}, w_{i0}, A_{i0}, U_{i0}\}, i = 1,2, \ldots, m_0$.

## 4.2. Adaptive Rule Generation and Merging

**(1) Distance-Based Statistical Monitoring:** This approach uses exponentially weighted statistics to adapt the distance threshold to recent input variations. The dynamic distance threshold is defined as:

$$\theta_{\mathrm{d}}(\mathrm{t}) = \mu_d(t) + \lambda_d \sigma_d(t), \quad \lambda_d > 0, \tag{11}$$

where $\mu_d(t)$, $\sigma_d(t)$ are the weighted mean and standard deviation of the nearest-rule distance, and $\lambda_d$ sensitivity to deviations.

Rule generation considers both input novelty and model complexity, as defined in Criterion 3.1.

**Criterion 3.1. Rule Generation:** A new rule $R_{M+1}$ is generated when

$$[\boldsymbol{d_{min}}(\boldsymbol{t}) > \boldsymbol{\theta_d}(\boldsymbol{t})\,] \wedge M_t < M_{max} \tag{12}$$

where $M_t$ is the current number of rules and $M_{max}$ is the maximum allowable number of rules.

**(2) Rule Merging:** Rule merging reduces redundancy by combining rules with similar antecedent and consequent parameters [26,34]. The Euclidean distance between two rule centers is calculated as:

$$d_{i,j}^{(c)} = \left|\left|c_i - c_j\right|\right|_2 = \sqrt{\sum_{l=1 \to n} \left(c_{il} - c_{jl}\right)^2} \tag{13}$$

For Gaussian antecedent functions, the normalized distance between the rule centers is given by

$$D_{j \to i} = \sqrt{\sum_{l=1}^{n} \left(\frac{(c_{il} - c_{jl})}{\sigma_{il}}\right)^2} \tag{14}$$

Where $c_i$ *and* $c_j$ are the rule centers, and $\sigma_{il}$ represents the Gaussian width of rule $R_{il}$. The overlap condition ensures that at least one rule center lies within the $k_\sigma$-confidence region of the other.

**Criterion 3.2. Similarity-Based Rule Merging:** Two rules $R_i$ and $R_l$ are merged when all the following conditions are satisfied:

$$d_{ij}^{(c)} \leq \theta_{merge} \wedge d_{ij}^{(\beta)} \leq \varepsilon_\beta \quad \wedge \quad (D_{i \to j} \leq k_\sigma \;\vee\; D_{j \to i} \leq k_\sigma) \qquad (15)$$

where $\theta_{merge}$ is the antecedent-proximity threshold, $\varepsilon_\beta$ is the consequent-parameter similarity threshold, and $k_\sigma$ defines the Gaussian overlap boundary.

### 4.3. Pseudo-Algorithm

Online learning with Dynamic Thresholding, Rule Merging, and Rule Pruning pseudo-algorithms of the proposed model is presented in Table 2.

**Table 2.a:** Program initialization, dynamic threshold and rule update

**Input:**
Current input $x_t = [x_{1,t}, x_{2,t}]^T$, target output $y_t$

**Output:**
Predicted output $\hat{y}_t$

**Initialization**

```
Load predefined initial rule base:
  ℛ(0) = {(c_i, σ_i, w_i, A_i, U_i)}_(i=1)^m_0 _i=1
m ← m_0
d̄ ← 0,  s_d ← 0
θ_t ← θ_min
t ← 0
```

**Persistent state:**

```
S= {ℛ, d̄ ,θ_t  s_d ,  t}
```

**Online operation**

```
t ← t + 1
if t ≤ N_warm then
    η_t ← η_init
else
    η_t ← η
End If
for i = 1, …, m do
    d_i ← ‖x_t − c_i‖_2
end for
i* ← arg min_i d_i ,   d_min ← d_{i*}
```

**Dynamic threshold update**

```
d̄ ← (1 − α_d) d̄ + α_d d_min
s_d ← (1 − α_s) s_d + α_s |d_min − d̄|
θ_t ← clip( d̄ + κ s_d ,  θ_min ,  θ_max )
```

**Rule evolution**

```
if d_min > θ_t  and  m < m_max then
    m ← m + 1
    c_m ← x_t ,  σ_m ← σ_0 ,  w_m ← [y_t , 0 , 0]^T
    A_m ← 0 ,  U_m ← 1
    i* ← m ,  newRule ← TRUE
else
    newRule ← FALSE
end if
```

**Winning-rule adaptation**

```
if newRule = FALSE then
    c_{i*} ← c_{i*} + η_t (x_t − c_{i*})
    σ_{i*} ← max[ σ_min ,  σ_{i*} + η_t (½‖x_t − c_{i*}‖_1 − σ_{i*}) ]
```

```
    y_{i*} ← w_{i*}^T [1 , x_{1,t} , x_{2,t}]^T
    e_t ← clip( y_t − y_{i*} ,  −e_max ,  e_max )
    w_{i*} ← w_{i*} + η_t e_t [1 , x_{1,t} , x_{2,t}]^T
end if
```

**Rule utility and age update**

```
for i = 1, …, m do
    A_i ← A_i + 1
    U_i ← λ U_i
end for
U_{i*} ← U_{i*} + 1
```

**Table 2.b:** Rule Merging

**Rule merging**

```
i ← 1
while i < m do
    j ← i + 1 ,  merged ← FALSE
    while j ≤ m do
        d_ij ← ‖c_i − c_j‖_2
        Δw_ij ← ‖w_i − w_j‖_2
        if d_ij ≤ θ_merge  and  Δw_ij ≤ ε_w then
            q_i ← U_i + 1 ,  q_j ← U_j + 1 ,  q ← q_i + q_j
            c_i ← (q_i c_i + q_j c_j) / q
            σ_i ← (q_i σ_i + q_j σ_j) / q
            w_i ← (q_i w_i + q_j w_j) / q
            A_i ← min(A_i , A_j) ,  U_i ← U_i + U_j
            Remove rule j ,  m ← m − 1
            merged ← TRUE
            break
        end if
        j ← j + 1
    end while
    if merged = FALSE then
        i ← i + 1
    end if, End while
```

**Table 2.c:** Rule Pruning

**Rule pruning**

```
i ← 1
while i ≤ m do
    if A_i ≥ A_min  and  U_i < U_min  and  m > m_min then
        Remove rule i
        m ← m − 1
    else
        i ← i + 1
    end if
end while
```

**Table 2.d:** E-DENFIS Final Output Prediction

**E-DENFIS prediction**

```
for i = 1, …, m do
    d_i ← ‖x_t − c_i‖_2
end for
K_act ← min(K , m)
I_K ← indices of the K_act smallest values of d_i
for each i ∈ I_K do
    μ_i ← exp( − ‖x_t − c_i‖_2^2 / (2 σ_i^2) )
    y_i ← w_i^T [1 , x_{1,t} , x_{2,t}]^T
end for
```

```
if ∑_{i∈I_K} μ_i < ε_μ then
    ŷ_t ← (1 / K_act) ∑_{i∈I_K} y_i
else
    ŷ_t ← ( ∑_{i∈I_K} μ_i y_i ) / ( ∑_{i∈I_K} μ_i )
end if
return ŷ_t
```

### 4.3. Design of the E-DENFIS-PI Based MPPT Controller

The proposed MPPT controller employs a hybrid intelligent control architecture that integrates a DENFIS model with a PI controller. This design establishes an adaptive mapping mechanism to capture the complex, non-linear relationship between wind dynamics and the optimal operating point of the wind turbine system [35,36]. The E-DENFIS model is configured in this study, a two-input configuration is selected: wind speed $(v_w)$ measured by an anemometer, and pitch angle $(\beta)$ measured by a pitch encoder. The model output is defined as the optimal reference power $(P_{\text{ref}})$ [35,36]. This formulation allows the controller to directly map the non-linear function $P_{\text{ref}} = f(v_w, \beta)$ without relying on an explicit aerodynamic turbine model. The internal structure of the E-DENFIS controller is based on an evolving Takagi-Sugeno fuzzy inference system, where online evolving learning mechanisms, dynamically updating its fuzzy rule base through clustering and recursive least squares estimation, and the generated fuzzy rules are formed such that:

$$IF\ (v_w\ is\ A_i)\ AND\ (\beta\ is\ B_i)\ THEN\ P_{\text{ref}} = f_i(v_{w,}\beta) \tag{16}$$

where $A_i$ and $B_i$ are fuzzy sets, and $f_i$ represents a local linear model. These rules are not predefined, instead, they are created, updated, and pruned online using clustering techniques and recursive least squares estimation. The output of the E-DENFIS model, $P_{\text{ref}}$ represents the estimated optimal mechanical power and serves as the reference signal for the control system, following the approach introduced in [2,37]. To interface this power reference with the electrical subsystem, it is converted into a reference current using system variables such as DC-link voltage or rotor speed. The reference current is expressed as:

$$I^* = \frac{P_{\text{ref}}}{V_{dc}} \tag{17}$$

where $T_e, \omega_r$ is estimated mechanical power, electrical torque and rotor speed. The block diagram of the proposed MPPT technique is presented in Fig 2.

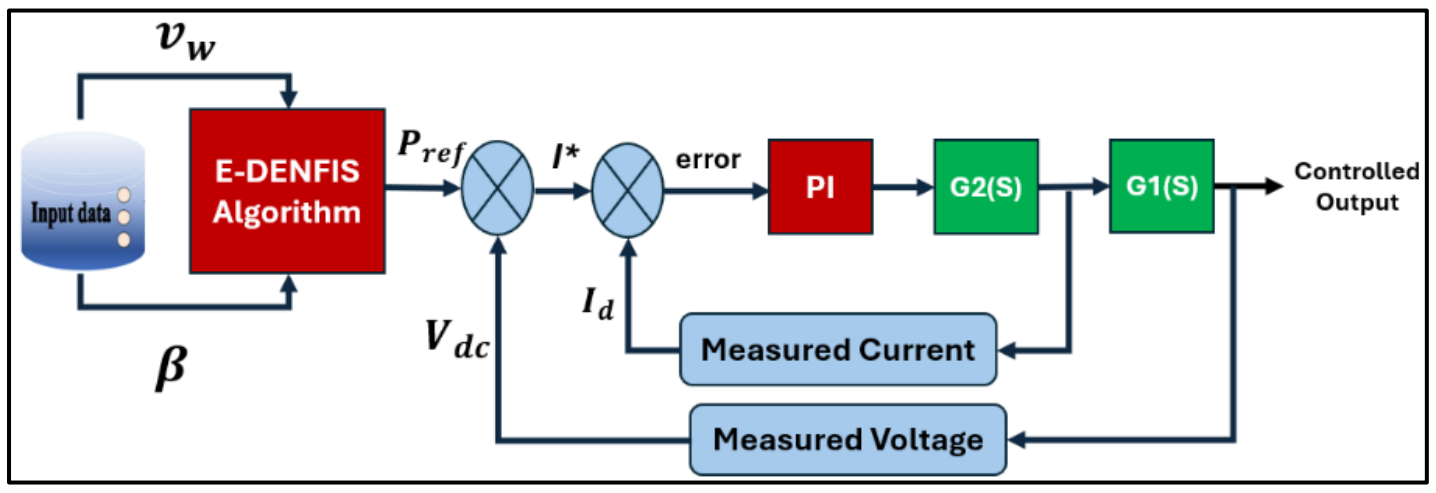

**Figure. 2.** E-DENFIS-PI controller strategy.

## 5. Experiment Setup

This section describes the experimental framework used to implement and evaluate the proposed E-DENFIS-PI-based MPPT controller.

### 5.1 Software Environment and Simulation Setup

The proposed intelligent MPPT controllers were implemented in MATLAB/Simulink (R2024a), selected for its flexibility in algorithm development and integration of power system components. Simulations were executed on a Lenovo computer equipped with 8 GB RAM and a 12th Gen Intel Core i3-1215U processor (1.20 GHz, 4 cores/6 threads). A variable-step numerical solver with automatic selection was used, which resolved to the ode45 solver across all experiments. A relative tolerance of 1×10−3 was applied to ensure numerical stability while allowing adaptive step-size adjustment during transient conditions. The system operates as a discrete-time process with a fixed sampling time of 2×10−5s.

## 5.2 System Configuration and Input Definition

The WECS is configured as a 3kW small-scale generation system consisting of a wind turbine, a PMSG, an uncontrolled diode rectifier, and a DC-DC boost converter. Detailed system parameters are provided in Table 3 [38] and the design parameters of the converter are analytically justified in [2,38], and the complete set of simulation conditions illustrates Fig 3.

**Table 3:** Parameters of the PMSG-WT system

| Wind turbine | Value and unit | PMSG | Value and unit | Boost converter | Value and unit |
| --- | --- | --- | --- | --- | --- |
| Radius | 1.5048 m | Rated Power | 3 kW | L | 75 $mH$ |
| Air density | 1.225 $\text{Kg/m}^3$ | Pole pairs | 4 | $C_{in}$ | 0.468 $\mu F$ |
| Rated Power | 3 kW | Stator resistance (Rs) | 0.468 $\Omega$ | $f_s$ | 5000 Hz |
| $C_p$ | 0.43 | Stator inductance $Ld = Lq$ | 3.34 $mH$ | $R_L$ | 54 $\Omega$ |
| $\lambda$ | 7.20 | Moment of inertia (J) | 0.00496 $\text{kg.m}^2$ | $V_{in}$ | 200 Volts |

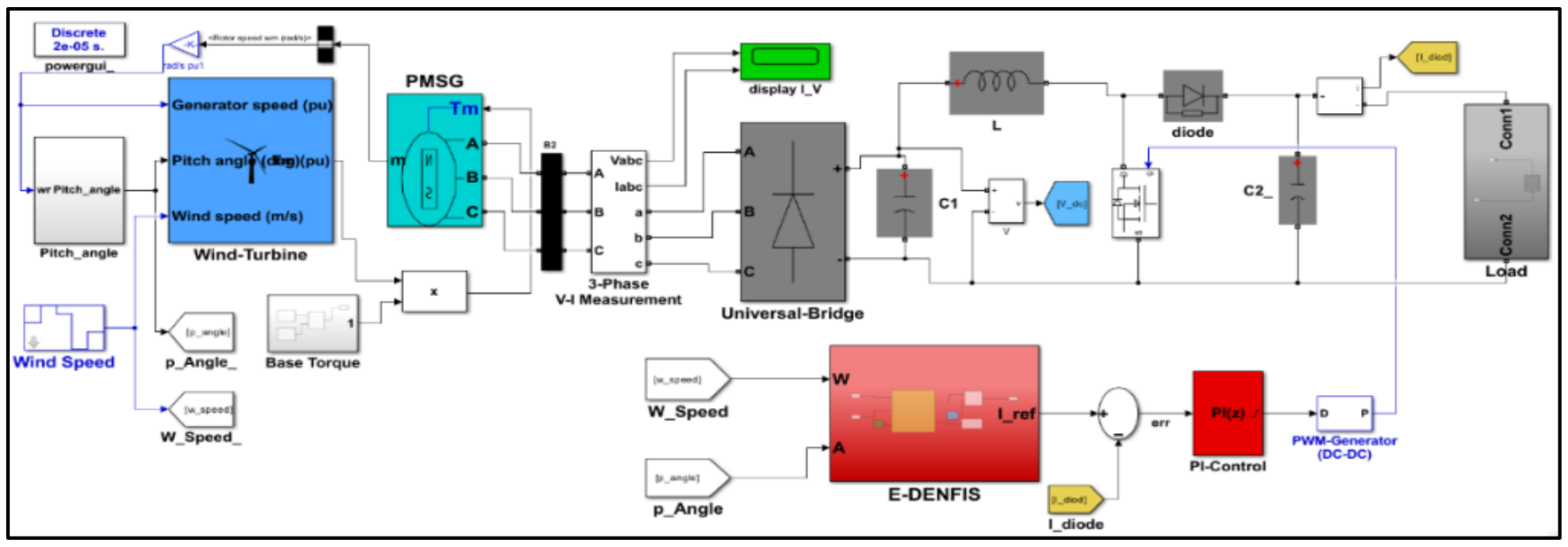

**Figure. 3:** SIMULINK model for the proposed system and E-DENFIS model

## 5.3. Model development, Hyperparameter Settings and Tuning

An offline evaluation process was conducted to initialize and assess the learning capability of the E-DENFIS model as in [2]. A synthetic dataset of 2000 datapoints were generated using the aerodynamic wind turbine, covering wind speeds from 5-25 m/s and $\beta$ angles from 0°-20°. The input variables consist of $v_w$ and $\beta$ while the corresponding optimal $P_{\text{ref}}$ is used as the target. All variables were normalized to improve numerical stability. This offline phase serves two main purposes: (i) to establish a baseline assessment of the E-DENFIS model’s ability to approximate the nonlinear relationship between input variables and optimal power; (ii) to determine hyperparameter values that balance model accuracy, complexity, and generalization capability. The E-DENFIS hyperparameters were tuned through systematic evaluation, and the selection was based on minimizing prediction errors. The optimal configuration was chosen according to statistical performance indicators such as RMSE, MAE, MAPE, and $R^2$.

## 5.4 Dynamic Response and MPPT Performance Evaluation

To quantitatively assess the effectiveness of the proposed E-DENFIS controller, several performance metrics are considered. The dynamic response is evaluated using standard time-domain specifications, namely delay time, rise time, peak time, overshoot, undershoot, and settling time, which provide insight into the controller's transient behavior and stabilization characteristics following changes in operating conditions. In addition, the MPPT tracking efficiency is evaluated under deterministic, wind-gust, and stochastic wind profiles.

- **Deterministic wind profile**

A deterministic wind profile that describes how wind speed changes with height above the ground. It changes from 10 m/s, 12 m/s, 11 m/s, 7 m/s, and 9 m/s, is applied, as adopted from [2].

- **Wind gust profile**

The sudden variations in wind speed are often represented using a cosine-based gust model. This model enables the evaluation of controller performance and power-extraction capability under transient wind conditions such as short-term gusts and rapid changes in wind speed [11,39]. The wind speed during a gust event can be expressed as

$$v_w(t) = \begin{cases} V_{g1}, & t < t_g \\ V_{g1} + \dfrac{G_{max}}{2}\left[1 - cos\left(\dfrac{2\pi(t - t_g)}{T_g}\right)\right], & t_g \le t \le t_g + T_g \\ V_{g2}, & t > t_g + T_g \end{cases} \tag{18}$$

where $T_g$, $V_{g1}, V_{g2}, t_g$ *and* $G_{max}$ are the gust period, initial and final wind speeds, gust onset time, and the maximum gust amplitude, respectively. This formulation provides a smooth and realistic transition between wind-speed levels, suitable for assessing MPPT controller robustness and dynamic response under gust conditions.

- **Stochastic Wind Speed Profile**

In MPPT control for a WECS, realistic wind fluctuations are modeled using a stochastic framework based on the first-order Dryden turbulence model [40,41]. The resulting spatial turbulence appears as time-varying velocity fluctuations on the blades. Transforming the Dryden spectrum into the time domain yields the fluctuation component $u_g(t)$ [41]:

$$\frac{du_g(t)}{\mathrm{dt}} = -\frac{V}{L_u}u_g(t) + \sigma_u\sqrt{\frac{2V}{\pi L_u}}\omega(t), \tag{19}$$

where $V, L_u, \sigma_u$ and $\omega(t)$ are the mean rated wind speed, characteristic turbulence scale length, the localized turbulence intensity and the zero-mean, unit-variance continuous white noise process. This first-order engineering model interpreted as a zero-mean *Ornstein-Uhlenbeck (OU)* stochastic process [41,42]:

$$dx_t = -\theta x_g dt + \sigma_{OU} dW_t \tag{20}$$

where $\theta$ mean reversion rate, $\sigma_{OU}$ diffusion coefficient governing the intensity of stochastic disturbances.

- **Integral Performance Indices**

To further assess tracking accuracy and quantify the cumulative tracking error, a set of integral performance indices are employed, including the Integral Absolute Error (IAE), Integral Squared Error (ISE), Integral Time-weighted Absolute Error (ITAE), and Root Mean Square Error (RMSE) [43,44].

$$ISE = \int_0^{t_{sim}} |e(t)|^2 dt \tag{21}$$

$$ITSE = \int_0^{t_{sim}} |te(t)|^2 dt \tag{22}$$

$$ITAE = \int_0^{t_{sim}} t\,|e(t)| dt \tag{23}$$

Where the error given by the difference in power $e(t) = p_{ref} - p_{measured}$ and $t_{sim}$ the simulation time.

- **Tracking Efficiency:**

Tracking efficiency represents the percentage of available maximum power extracted by the controller. Higher values indicate better MPPT performance.

$$\eta_{tr}(\%) = \frac{\int_0^T P_{act}\,(t)\,dt}{\int_0^T P_{max}\,(t)\,dt} \times 100 \tag{24}$$

*where $P_{act}$ is the extracted power, $P_{max}$ is the theoretical maximum power, and $T$ is the observation period.*

- **Computational cost**

To enable a fair comparison independent of solver execution length, the computational burden is evaluated using the processing cost per iteration in [2].

$$\textit{Cost per Iteration} = \frac{\textit{Total Simulation Time}}{\textit{Total Number of Calls}} \tag{25}$$

## 6. Results and Discussion

This section presents and discusses the results obtained from the proposed approach. The evaluation is structured into two main parts: offline, assesses the performance of the model, and online simulation results, illustrates the model’s behavior under different operating conditions.

### 6.1 Model Hyperparameter Selection

The E-DENFIS hyperparameters were selected using a sequential (coordinate-wise) search on the validation set. Six sensitive parameters were tuned: the number of active rules ($K$), learning rate ($\eta$), initial Gaussian width ($\sigma_0$), dynamic-threshold scaling factor ($\kappa$), rule-merging threshold ($\theta_{\text{merge}}$), and minimum dynamic threshold ($\theta_{\min}$). Parameters were optimized one at a time in the listed order. For each parameter, five candidate values were evaluated while all others remained fixed, and the value yielding the lowest validation RMSE was retained before tuning the next parameter. This required only 30 training runs, compared with $5^6 = 15{,}625$ for an exhaustive grid search. Validation RMSE was used as the selection criterion, while the number of rules was recorded as a measure of model complexity. The remaining parameters ($\eta_{\text{init}}$, $N_{\text{init}}$, $\alpha_d$, $\alpha_s$, $\theta_{\max}$, $\varepsilon_w$, $\lambda$, $U_{\min}$, $A_{\min}$, and $\varepsilon_\mu$) were fixed at empirically determined values. The final configuration (Table 4) produced a compact rule base of 69 rules and achieved test-set performance of MAE = 0.124 kW, RMSE = 0.20 kW, $R^2 = 0.973$, and MAPE = 15.57%. Owing to its evolving architecture, this configuration was adopted for the online MPPT controller as a trade-off between tracking accuracy, model complexity, and robustness under non-stationary conditions.

**Table 4:** E-DENFIS Test Performance Metrics

| Metrics | MAE (kW) | RMSE (kW) | $R^2$ | MAPE (%) | # Rules |
|---|---|---|---|---|---|
| Value | 0.124 | 0.20 | 0.973 | 15.57 | 69 |
| **Parameter** | **Symbol** | **Initial value** | **Parameter** | **Symbol** | **Initial value** |
| Minimum retained rules | $m_{\min}$ | 1 | Dynamic-threshold scaling factor | $\kappa$ | 2 |
| | | | Minimum dynamic threshold | $\theta_{\min}$ | 0.253 |
| Initial number of active rules | $K$ | 3 | Maximum dynamic threshold | $\theta_{\max}$ | 5.00 |
| Nominal learning rate | $\eta$ | 0.05 | Rule-merging threshold | $\theta_{\text{merge}}$ | 0.50 |
| Initial Gaussian width | $\sigma_0$ | 0.30 | Consequent similarity threshold | $\varepsilon_w$ | 6.00 |
| Initial learning rate | $\eta_{\text{init}}$ | 0.15 | Utility-decay factor | $\lambda$ | 0.71 |
| Initial adaptation period | $N_{\text{init}}$ | 20 | Minimum utility | $U_{\min}$ | 0.81 |
| Distance-statistics update factor | $\alpha_d$ | 0.05 | Minimum rule age | $A_{\min}$ | 9.0 |
| Deviation update factor | $\alpha_s$ | 0.05 | Minimum activation sum | $\varepsilon_\mu$ | 10 |

## 6.2 Online Simulation Results and Discussion

This analysis evaluates the online tracking capability, dynamic response, and steady-state performance of the proposed E-DENFIS-based MPPT controller in comparison with the standard DENFIS, ANFIS and ANN controllers under varying wind-speed conditions. Emphasis is placed on the ability of E-DENFIS to maintain the optimal operating point while responding rapidly to abrupt changes in the wind profile, without introducing significant transient delay or oscillations.

### 6.2.1 Different Wind Speed Profiles Simulation

System performance is evaluated under three wind-speed profiles: **deterministic**, **gust**, and **stochastic**. The deterministic profile provides a controlled baseline with predictable wind-speed variations, the gust profile represents sudden wind fluctuations, and the stochastic profile captures random wind-speed behavior. All profiles are generated online in MATLAB using predefined random seeds to ensure consistent and reproducible simulation results.

#### *Scenario 1: Deterministic wind profile*

The system is simulated over a duration of 5 seconds under varying wind speed conditions. The wind speed ranges from a minimum of 7 m/s to a maximum of 12 m/s, as illustrated in Fig. 4. A deterministic wind speed of 10 m/s, 12 m/s, 11 m/s, 7 m/s, and 9 m/s, are applied.

Figures 5-7 compare the aerodynamic and converter responses of ANN (green), ANFIS (blue), standard DENFIS (black) and the proposed E-DENFIS (red). All controllers converge to the optimal operating region; however, E-DENFIS exhibits faster response, no initial delay, and smaller transient deviations during wind-speed changes. It achieves closer tracking of the optimal power coefficient, TSR, rotor speed,

electromagnetic torque, duty cycle, voltage, and output power, with reduced oscillations and faster recovery following disturbances. The brief transient spike around 3 s is caused by the abrupt wind-speed variation, after which E-DENFIS rapidly restores stable operation. The boost converter maintains the expected voltage gain and delivers approximately 3 kW, confirming effective MPPT operation for both controllers. However, standard DENFIS exhibits a noticeably longer settling time across all signals compared with E-DENFIS, indicating slower transient response. In contrast, E-DENFIS achieves faster settling and improved tracking consistency, attributable to its evolving rule base, self-adaptive thresholding, and adaptive rule-merging mechanisms. These enhancements facilitate continuous online adaptation while maintaining a compact and efficient fuzzy structure. Consequently, E-DENFIS demonstrates superior tracking accuracy, transient response, and operational stability compared with standard DENFIS, ANN, and ANFIS.

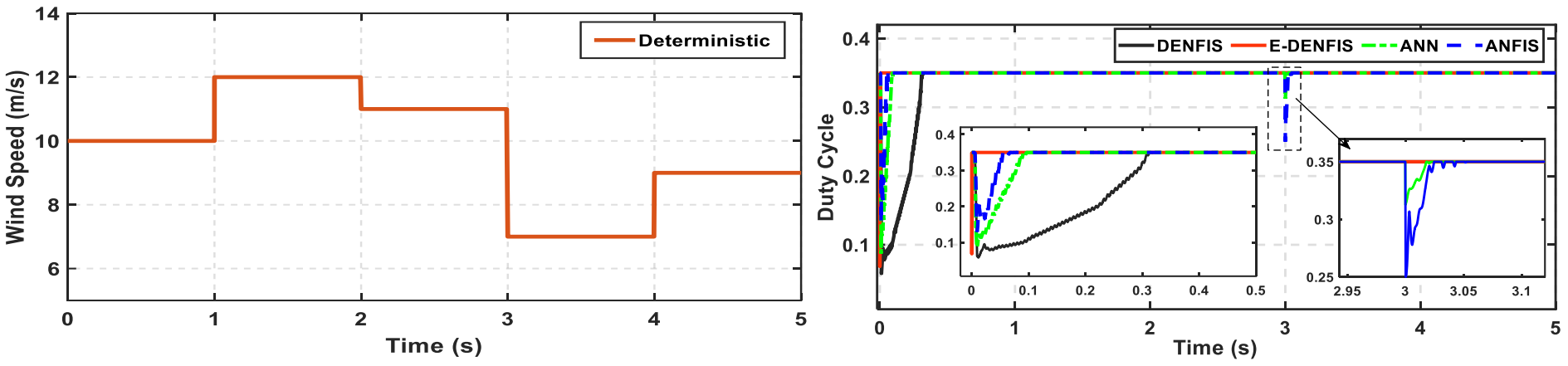

**Figure 4:** (a) Deterministic wind profile, (b) Duty cycle

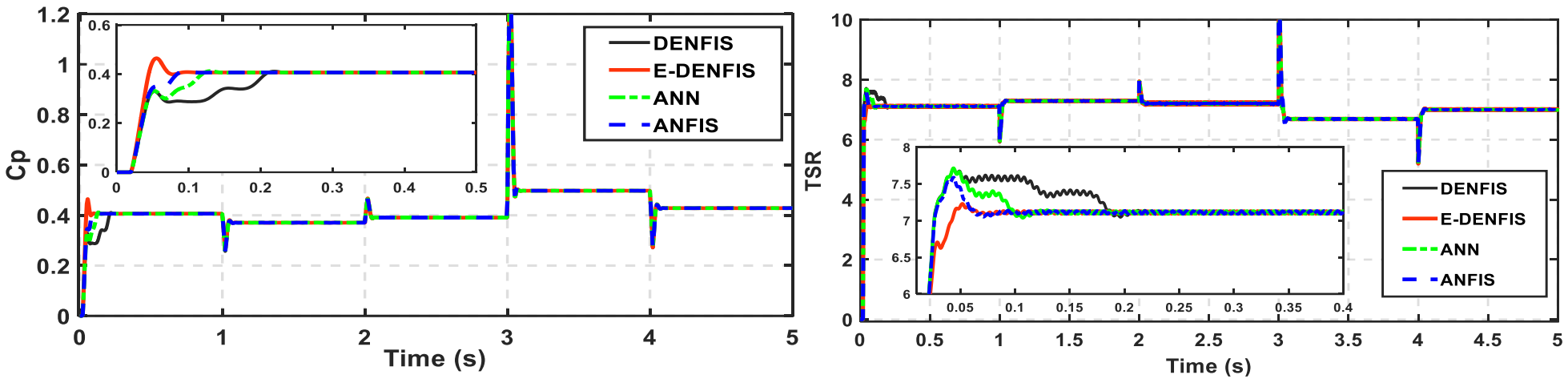

Figure 5: (a) Power coefficient, (b) TSR

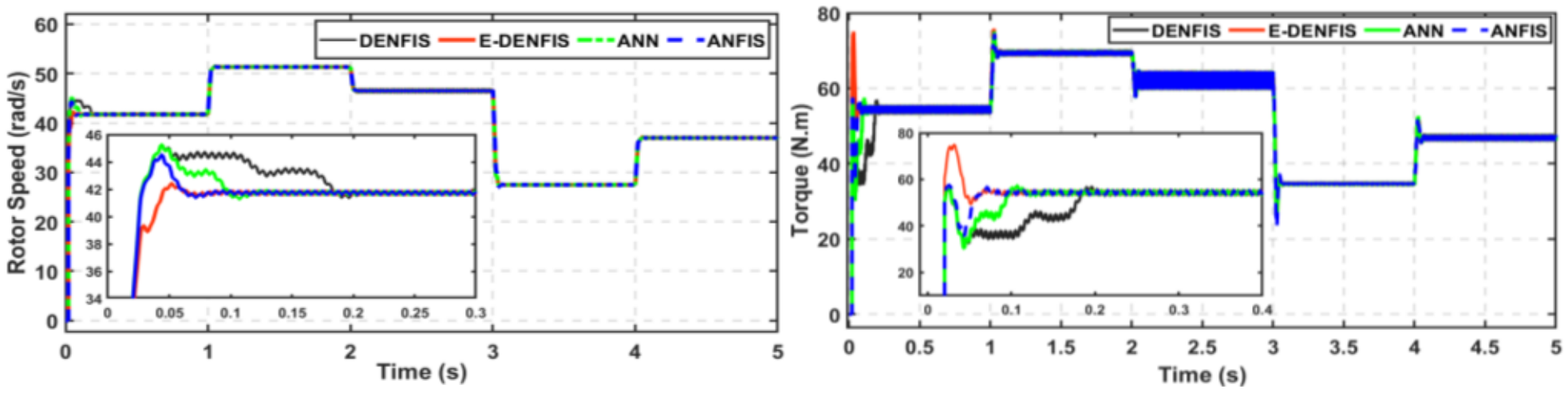

**Figur**e 6: (a) Rotor speed, (b) Electromagnetic Torque

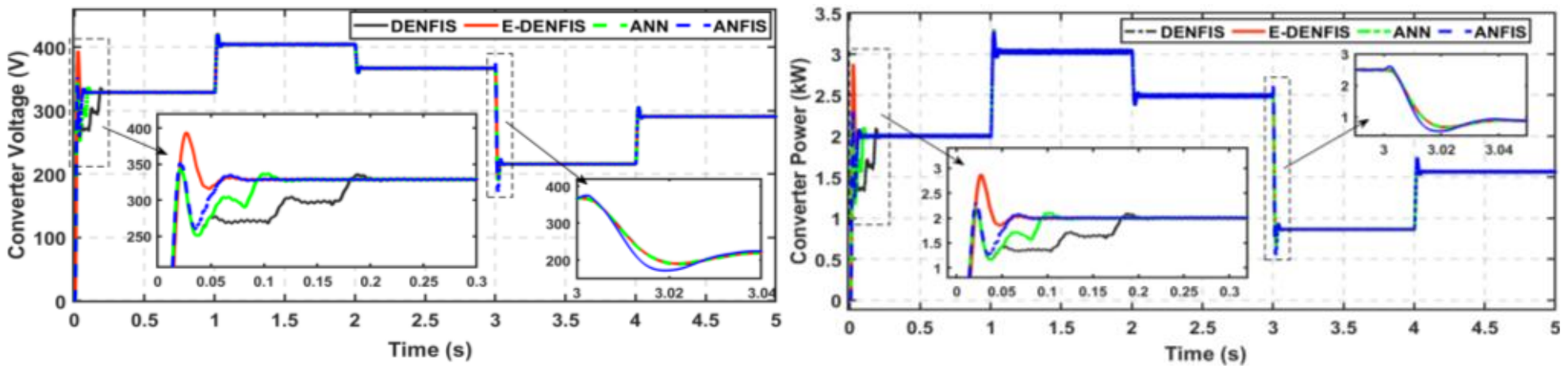

**Figure 7:** Converter (a) voltage, (b) Power output

### ***Scenario 2: Wind gust profile***

Figure 8(a) shows the gust wind profile, with wind speed increasing to 12 m/s between 3 s and 6 s. The corresponding $C_p$, TSR, duty cycle, rotor speed, and converter power responses are presented in Figs. 8-10. All controllers maintain operation near the optimum point, and same trend is observed in longer settling time across all signals for DENFIS; however, E-DENFIS exhibits faster stabilization, negligible delay, and reduced oscillations during gust disturbances. It provides smoother $C_p$ and TSR tracking, maintains stable duty-cycle regulation, and achieves faster rotor-speed and power adaptation with minimal fluctuations. These results demonstrate the ability of E-DENFIS to sustain stable and efficient MPPT operation under rapid wind-speed variations through its adaptive learning and rule-management mechanisms.

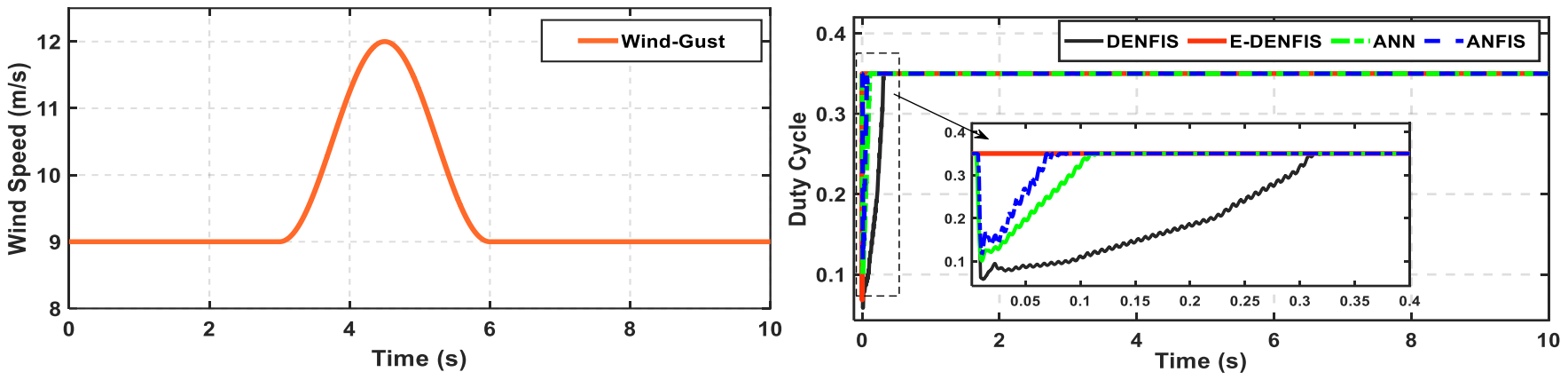

**Figure 8:** (a) Wind gust profile, (b) duty cycle

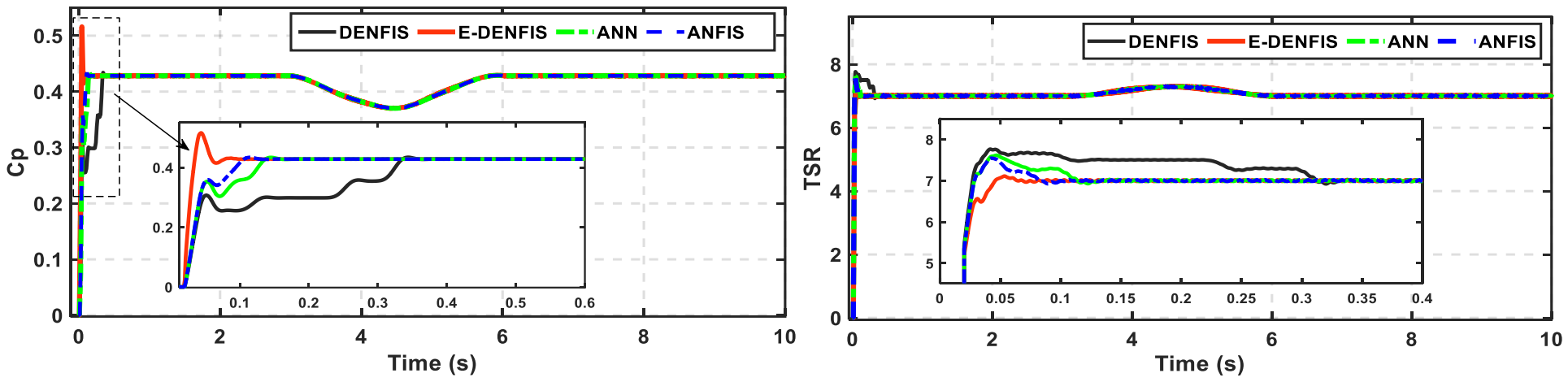

**Figure 9:** (a) Power coefficient (Cp), (b) TSR

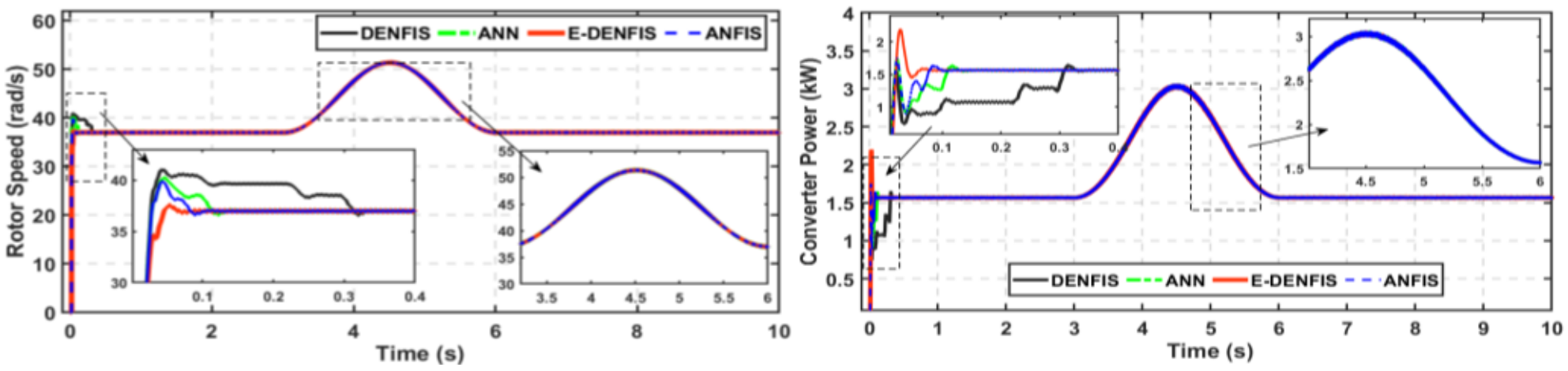

**Figure 10:** (a) Rotor Speed, (b) Converter power

### ***Scenario 3: Stochastic Wind Speed Profile***

This scenario evaluates the MPPT performance of the proposed E-DENFIS and the benchmark models under stochastic wind conditions using the $C_p$, TSR, duty cycle, rotor speed, and converter power responses shown in Figs. 11-13. All controllers operate near the optimal region; standard DENFIS exhibit longer undershoot, while E-DENFIS exhibits smoother duty-cycle regulation, reduced oscillations, and more stable $C_p$ and TSR tracking during rapid wind variations. It also provides closer rotor-speed tracking and maintains more stable converter power extraction with lower delays and fewer transient fluctuations than ANN and ANFIS. These improvements are enabled by the evolving rule base, adaptive thresholding, and rule-merging mechanisms, which support continuous online adaptation to changing wind conditions.

Consequently, E-DENFIS achieves superior tracking consistency and stable MPPT operation under stochastic wind profiles.

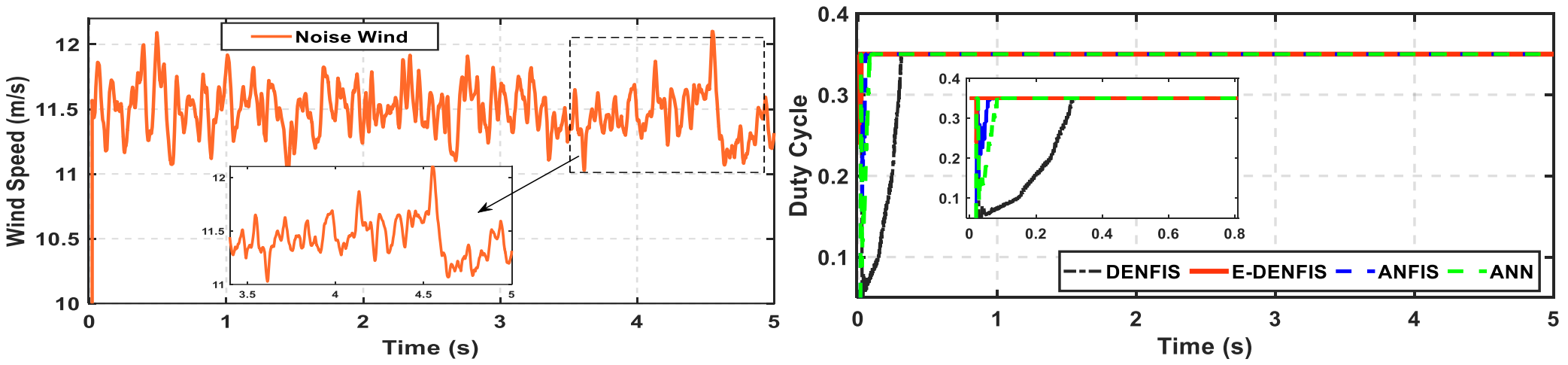

**Figure 11**: (a) Stochastic wind profile, (b) Duty cycle

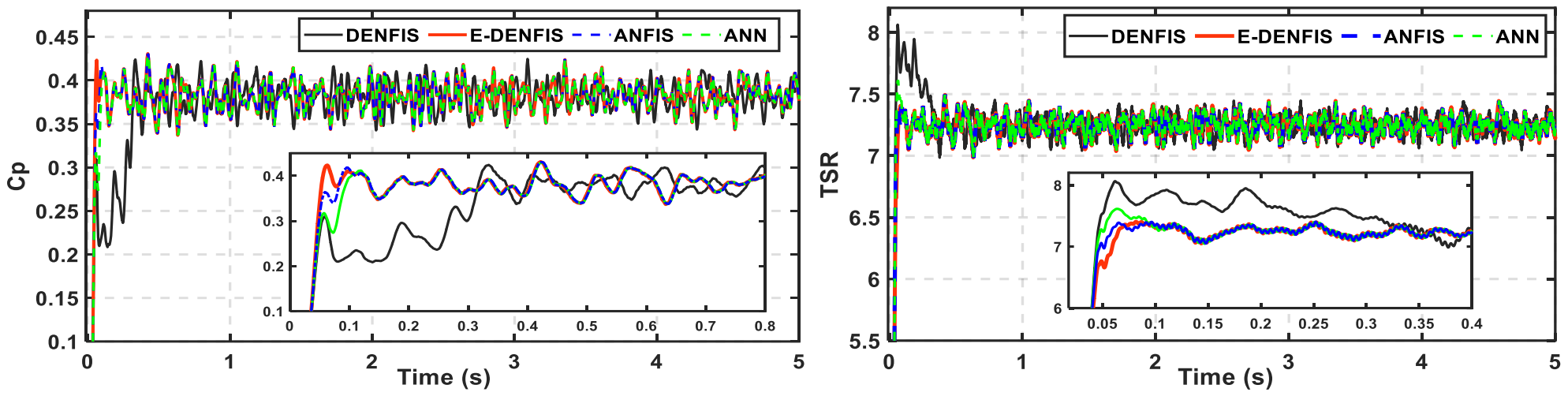

**Figure 12**: (a) Power coefficient, (b) TSR

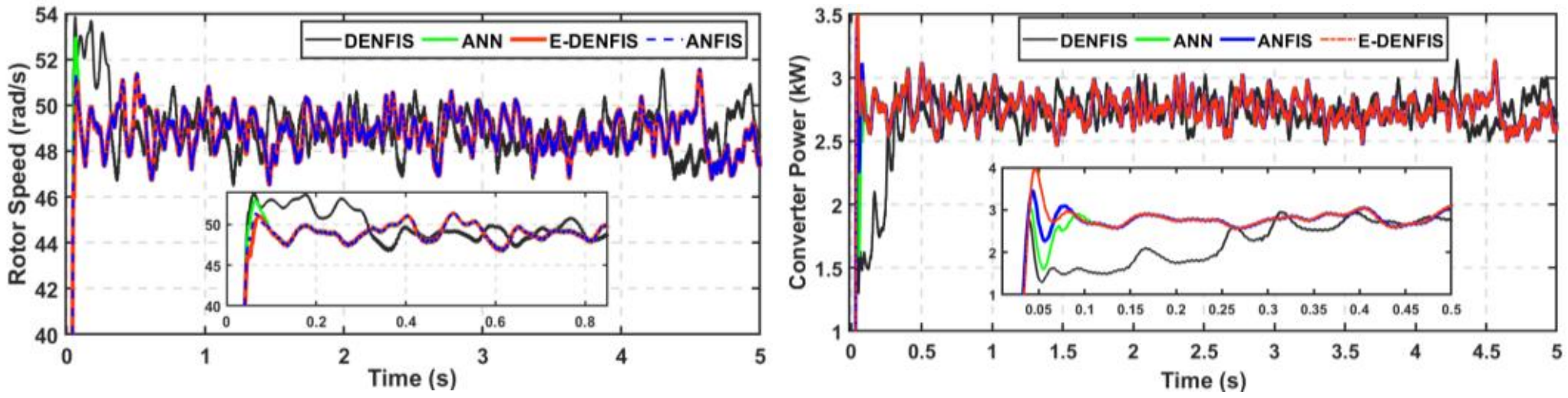

**Figure 13**: (a) Rotor speed, (b) Converter power

### 6.2.2. Transient Response and Efficiency Analysis

- ***Step response analysis***

***Table 5*** compares *the transient response characteristics of the Standard DENFIS, ANN, ANFIS, and proposed E-DENFIS controllers under step-change conditions.*

**Table** 5: Comparison of power step response metrics

| Model | Steady-State Value | Settling Time (s) | Overshoot (%) | Peak Time (s) | Undershoot (%) | Rise Time (s) | Delay Time (s) |
| --- | --- | --- | --- | --- | --- | --- | --- |
| **DENFIS** | 2.000 | 0.196 | 8.695 | 0.021 | 41.558 | 0.007 | 0.015 |
| **ANN** | 2.001 | 0.120 | 9.579 | 0.021 | 41.711 | 0.007 | 0.014 |
| **ANFIS** | 2.002 | 0.076 | 14.85 | 0.021 | 37.759 | 0.006 | 0.014 |
| **E-DENFIS** | 1.999 | 0.072 | 44.17 | 0.027 | 8.271 | 0.007 | 0.015 |

The E-DENFIS achieves the fastest settling time (0.072 s), representing a 63.3% reduction relative to the Standard DENFIS controller (0.196 s), and an 80.1% reduction in undershoot (8.271% versus 41.558%).

These improvements indicate faster transient recovery and reduced downward deviations following the initial response. Furthermore, E-DENFIS maintains steady-state tracking accuracy comparable to the reference, while its rise and delay times remain consistent with those of the benchmark controllers, indicating that online rule evolution introduces no appreciable response delay. However, these improvements are accompanied by a higher overshoot of 44.177%, compared with 8.695%, 9.579%, and 14.854% for the DENFIS, ANN, and ANFIS controllers, respectively. Its peak time is also marginally longer (0.027 s versus 0.021 s for the other controllers). Although the reduced undershoot and settling time demonstrate improved transient recovery, the pronounced overshoot represents a potential limitation, as excessive power excursions may introduce additional electrical and mechanical stress. This trade-off suggests that further tuning of the adaptive parameters is necessary to moderate the initial overshoot without compromising the controller's rapid settling and recovery characteristics. Thus, E-DENFIS demonstrates improved transient stabilization, particularly in terms of settling time and undershoot, while preserving steady-state accuracy and responsiveness. These results suggest that its adaptive thresholding and rule-management mechanisms support effective online adaptation under changing operating conditions. Nevertheless, the higher overshoot indicates that improved transient damping remains an important consideration. The corresponding step responses are illustrated in Fig. 14.

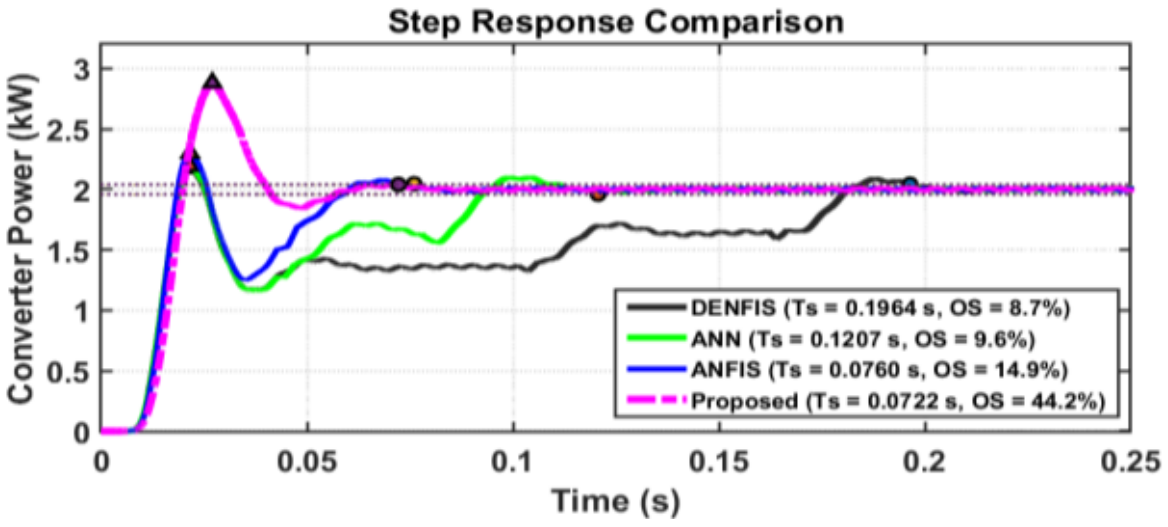

**Figure 14:** Power step response signal

- **Error and Efficiency Metrics in deterministic wind profile**

**Table 6** compares the error performance indices (IAE, ISE, ITAE, and steady-state RMSE) and average MPPT tracking efficiency of the DENFIS, ANN, ANFIS, and proposed E-DENFIS controllers.

**Table 6:** Error Indices and efficiency Metrics Comparison

| Model | IAE | ISE | ITAE | Steady-State RMSE | Avg tracking efficiency |
| --- | --- | --- | --- | --- | --- |
| DENFIS | 0.1097 | 0.0957 | 0.0079 | 0.0125 | 98.92 % |
| ANN | 0.0638 | 0.0689 | 0.0025 | 0.0121 | 99.39 % |
| ANFIS | 0.0477 | 0.0604 | 0.0014 | 0.0120 | 99.56 % |
| E-DENFIS | 0.0463 | 0.0632 | 0.0012 | 0.0119 | 99.76 % |

E-DENFIS achieves the lowest IAE (0.0463), ITAE (0.00124), and steady-state RMSE (0.0119), indicating improved tracking accuracy, faster error attenuation, and tighter steady-state convergence (as shown in Fig. 15). Relative to the DENFIS controller, these indices decrease by 57.8%, 84.3%, and 4.8%, respectively. Although its ISE (0.0632) is marginally higher than ANFIS (0.0604), it remains 34.0% lower than the Standard DENFIS baseline, indicating that the higher initial overshoot has a limited effect on the overall accumulated squared error. Collectively, these results demonstrate the effectiveness of E-DENFIS in reducing tracking deviations and suppressing persistent transient errors. In terms of energy capture, all controllers maintain tracking efficiencies above 98%, with E-DENFIS achieving the highest average efficiency of 99.76%, followed by ANFIS (99.56%), ANN (99.39%), and Standard (98.92%). This represents a 0.84 percentage-point gain over the Standard controller, equivalent to a relative efficiency improvement of approximately 0.85%. More importantly, the corresponding tracking loss decreases from 1.08% to 0.24%, representing a 77.8% reduction in uncaptured power. E-DENFIS also improves efficiency over ANFIS and ANN by 0.20 and 0.37 percentage points, respectively. These gains suggest that online rule adaptation and management enhance tracking consistency and energy extraction across the evaluated operating conditions. E-DENFIS provides the strongest combined performance in terms of error minimization and energy capture. Its ITAE reduction of 84.3% relative to the DENFIS controller indicates that accumulated late-stage errors are reduced by more than three-quarters, while its 57.8% IAE reduction represents a gain of more than half. Despite the marginally higher ISE than ANFIS, its superior performance across the remaining indices and highest tracking efficiency establish E-DENFIS as the best-performing controller among the evaluated models.

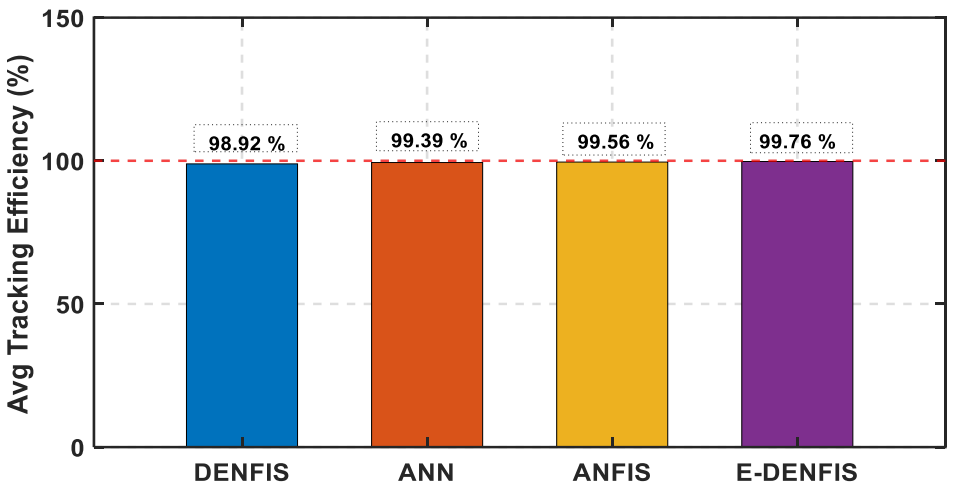

**Figure 15:** Average power tracking efficiency under deterministic profile

- **Models tracking efficiency in Gusts Wind Profiles**

***Table 7** compares the MPPT tracking efficiency of the* DENFIS*, ANN, ANFIS, and proposed E-DENFIS controllers under wind gust conditions (Fig. 16).*

**Table 7:** MPPT Model average tracking efficiency in wind gust

| Model tracking efficiency | | | |
| --- | --- | --- | --- |
| E-DENFIS (%) | ANFIS (%) | ANN (%) | DENFIS |
| 97.70 % | 97.59 % | 97.53 % | 96.95 % |

E-DENFIS achieves the highest efficiency (97.70%), followed by ANFIS (97.59%), ANN (97.53%), and the Standard controller (96.95%). Although the gains over ANN and ANFIS are modest (0.17 and 0.11 percentage points, respectively), E-DENFIS improves efficiency over the DENFIS baseline by **0.75** percentage points, indicating more consistent power tracking under fluctuating wind conditions. Compared with the deterministic scenario, all controllers exhibit lower efficiencies under gust conditions, reflecting the increased tracking difficulty associated with abrupt wind-speed variations. Nevertheless, E-DENFIS maintains the highest efficiency, suggesting improved adaptability to transient disturbances. This performance is consistent with its pre-initialized rule base, adaptive thresholding, and rule-merging mechanisms, which facilitate online rule-base adjustment under changing operating conditions. E-DENFIS demonstrates the best tracking performance under wind gust conditions, although its advantage over the other intelligent controllers remains relatively small.

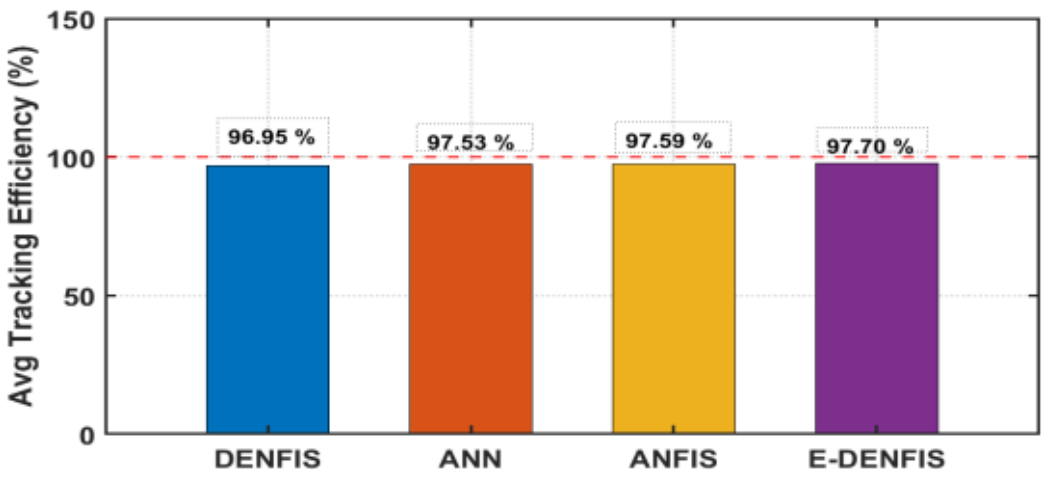

**Figure 16:** Average power tracking efficiency under wind gust

- **Models tracking efficiency in Stochastic Wind Profiles**

Table 8 compares the MPPT tracking efficiency of the controllers under stochastic wind conditions. E-DENFIS achieves the highest average efficiency (92.92%), followed by ANFIS (92.85%), ANN (92.70%), and the DENFIS controller (91.26%). Although the gains over ANFIS and ANN are modest (0.07 and 0.22 percentage points, respectively), E-DENFIS outperforms the DENFIS baseline by 1.66 percentage points, demonstrating improved tracking performance under highly variable wind conditions. Compared with deterministic and gust scenarios, all controllers exhibit lower efficiencies under stochastic conditions, reflecting the greater difficulty of tracking unpredictable wind fluctuations as shown in Fig17. Nevertheless, E-DENFIS maintains the highest average efficiency, suggesting improved adaptability to irregular operating-point variations. This performance is consistent with its pre-initialized rule base, adaptive thresholding, and dynamic rule-merging mechanisms, which facilitate online adaptation while managing rule-base complexity. Thus, E-DENFIS exhibits the best tracking performance under stochastic conditions, although its advantage over ANFIS and ANN remains relatively marginal.

**Table 8:** MPPT Model tracking efficiency under stochastic wind conditions.

| Model Average tracking efficiency | | | |
| --- | --- | --- | --- |
| Proposed (%) | ANFIS (%) | ANN (%) | DENFIS |
| 92.92 % | 92.85 % | 92.70 % | 91.26 % |

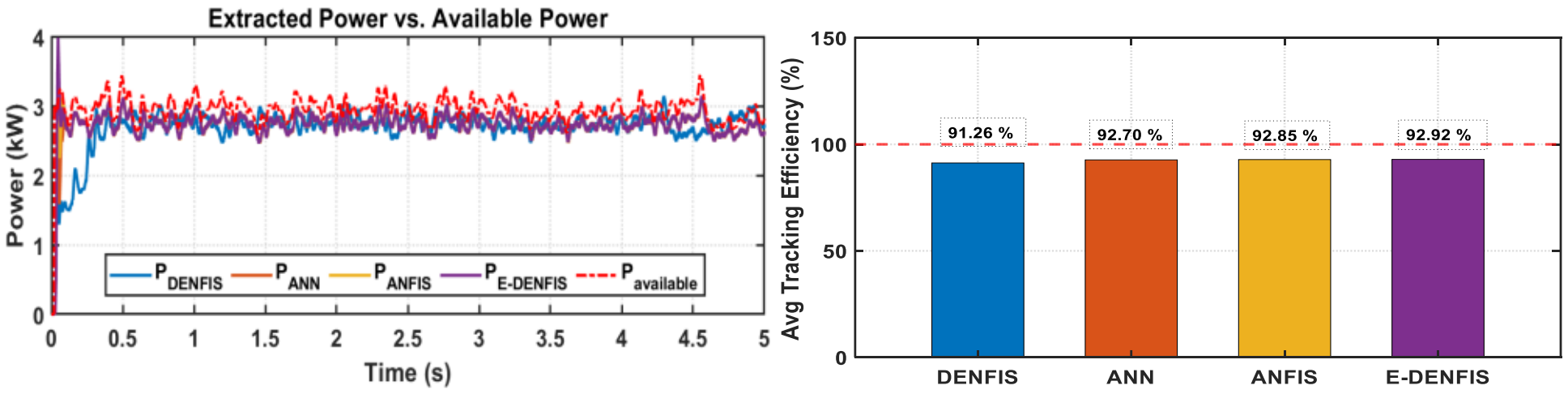

**Figure 17:** (a) Predicted vs available, (b) Average power tracking efficiency

## 6.3. Comparative Evaluation of the Computational Cost

**Table 9 gives** the solver statistics of E-DENFIS and Table 10 compares the computational cost and solver statistics of the ANN, ANFIS, DENFIS, and proposed E-DENFIS controllers as illustrated in Fig 18.

**Table 9:** Solver Statistics of E-DENFIS

| Execution Metric | Value | Derived / Solver Metric | Value |
| --- | --- | --- | --- |
| Total Sim. Time (s) | 86.371 | Cost per Iteration (µs) | 20.91 |
| Run Time (s) | 164.91 | Reset Freq. Ratio (%) | 1.82 |
| Run / Sim Ratio | 32.98 | Solver Resets | 75,005 |
| Total Steps | 350,005 | Zero Crossings | 125,010 |
| Total Calls | 4,130,261 | Failed Steps | 0 |

**Table 10:** Comparative Computational Cost and Solver Statistics [2]

| Normalized Metric | ANN | ANFIS | DENFIS | **E-DENFIS** |
|---|---|---|---|---|
| Cost per Iteration (µs) | 14.11 | 130.00 | 24.92 | 20.91 |
| Relative Cost Index* | 1.00 | 9.21 | 1.77 | 1.48 |
| Solver Reset Frequency Ratio (%) | 1.816 | 1.81 | 1.822 | 1.82 |
| Failed Steps / Exceptions | 0 | 0 | 0 | 0 |

*Normalized with respect to the ANN model (ANN = 1.00).

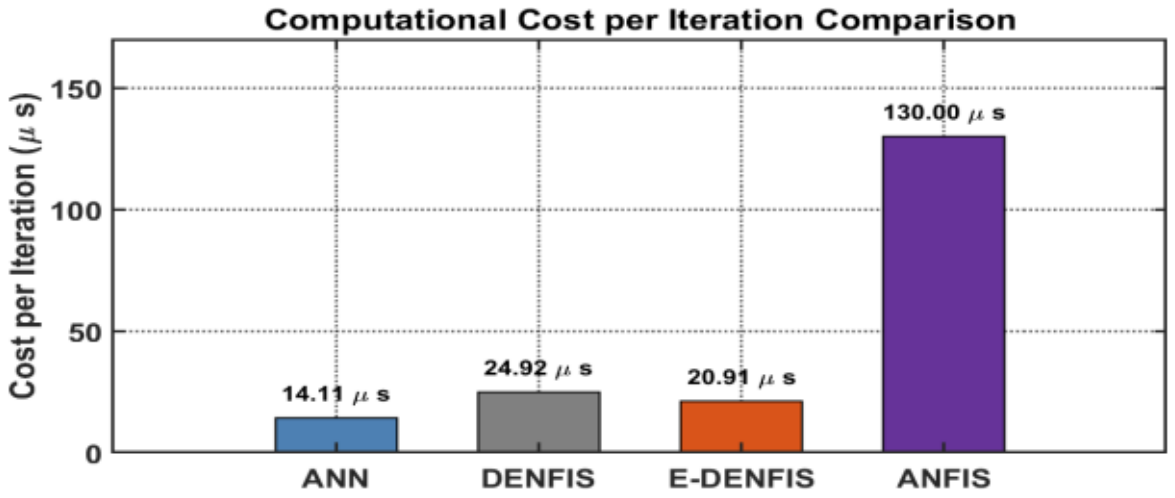

**Figure 18**: Computational cost comparison

E-DENFIS records a computational cost of 20.91 µs per iteration, corresponding to a relative cost index of 1.48 against ANN (1.00). Although this represents a 48% increase over ANN, E-DENFIS is substantially more computationally efficient than ANFIS (130.00 µs), reducing its cost by 83.9%. It also outperforms the DENFIS controller (24.92 µs) by 16.1%, demonstrating that its online rule-generation, adaptation, and merging mechanisms introduce no excessive computational overhead. Furthermore, all controllers exhibit comparable solver reset frequencies (1.81-1.82%) and record zero failed steps or exceptions, indicating reliable numerical execution. E-DENFIS achieves a favourable balance between computational efficiency and online adaptation, supporting its suitability for possible real-time-oriented MPPT applications, subject to validation of execution time on the intended deployment hardware.

## 6.4. Discussion of Dynamic, computational cost and Tracking Performance

The results show that E-DENFIS provides a favorable balance between dynamic response, tracking accuracy, energy capture, and computational efficiency. It achieves the fastest settling time among the evaluated controllers while maintaining comparable rise and delay times, indicating that online rule evolution introduces negligible response delay. Although E-DENFIS exhibits the highest overshoot, it also produces the lowest undershoot, resulting in faster recovery and smaller post-transient deviations. Tracking-efficiency results confirm the effectiveness of E-DENFIS under the three scenarios. It consistently attains the highest average efficiency and outperforms the DENFIS baseline, particularly under variable wind profiles. While improvements over ANN and ANFIS are modest, their consistency indicates better adaptability to changing operating conditions. Error metrics further support these findings, with E-DENFIS achieving the lowest IAE, ITAE, and steady-state RMSE. Compared with DENFIS, ITAE is reduced by more than 80% and IAE by over 50%, indicating lower accumulated and persistent tracking errors. Although its ISE is slightly higher than that of ANFIS due to the larger initial overshoot, the remaining indices confirm superior overall tracking performance. In addition, the average tracking efficiency increases by 0.84 percentage points over DENFIS, corresponding to a 77.8% reduction in uncaptured power. The computational cost of E-DENFIS requires about 48% more processing time than ANN but remains substantially more efficient than ANFIS and DENFIS, reducing their computational costs by approximately 84% and 16%, respectively. Despite the overhead associated with online rule generation, adaptation, and merging, computational demand remains moderate. All controllers also exhibited stable numerical performance, with no failed solver steps. The observed improvements stem from three key enhancements: *self-adaptive thresholding*, which regulates rule evolution; *pre-initialized fuzzy rules*, which reduce learning transients; and *adaptive rule merging,* which limits redundancy while maintaining a compact rule base. Therefore, E-DENFIS delivers the strongest combined performance among the evaluated controllers, achieving faster settling, lower tracking errors, higher energy capture, and competitive computational efficiency, albeit with increased overshoot and a modest computational cost relative to ANN.

## 7. Conclusion

This paper presented an E-DENFIS for MPPT in variable-speed PMSG-based wind energy conversion systems under deterministic, gust, and stochastic wind conditions. The proposed approach integrates self-adaptive thresholding, rule-base pre-initialization, and adaptive rule merging to improve adaptability while limiting rule-base growth. Simulation results showed that E-DENFIS achieved the highest tracking efficiencies among the evaluated controllers and consistently delivered the lowest IAE, ITAE, and steady-state RMSE. Compared with the Standard controller, ITAE was reduced by approximately 84%, while dynamic-response analysis revealed faster settling (0.072 s) and lower undershoot (8.27%). However, the high overshoot indicates a trade-off in transient performance that requires further refinement. The computational cost of E-DENFIS remained significantly less demanding than ANFIS while requiring more resources than ANN. Overall, the proposed controller provides a balanced compromise between tracking accuracy, adaptability, dynamic performance, and computational efficiency rather than a universal improvement across all metrics. Future work will focus on reducing overshoot through adaptive parameter tuning, evaluating the controller under hardware-in-the-loop conditions, and optimizing hyperparameters using metaheuristic methods.

**Declaration of generative AI and AI-assisted technologies in the manuscript preparation process**: During the preparation of this manuscript, the authors utilized ChatGPT to improve readability and refine the grammar. Following this assistance, the authors thoroughly reviewed and edited the content. The authors maintain full responsibility for the final text and the overall integrity of the published work.

**Acknowledgments:** This work was supported in part by the Centre of Excellence, Department of Computer Science, University of the Western Cape - South Africa.

**Conflict of Interest:** The authors declare that they have no competing or conflicting financial interests or personal relationships that could have appeared to influence the work reported in this paper.

**Author Contributions:** Floyd L. MABIALA**:** Conceptualization, methodology, software/theory formulation, writing-original draft preparation; Prof Clement N. NYIRENDA**:** Funding, validation, technical supervision of the experimental setup, writing-review and editing; Prof Atanda RAJI**:** Investigation, Validation, technical contribution to the experimental design; Prof Mohamed T.E. KAHN**:** Resources, Software, Study conception, Supervision.

# Reference

[1] S. Rodrigues, A.M. da Silva, P.V. Campos Souza, eFCMG: an evolving fuzzy classifier with participatory learning and multivariable gaussian for data stream, Evolving Systems 2025 16:2 16 (2025) 47-. https://doi.org/10.1007/S12530-025-09674-0.

[2] F.L. Mabiala, A. Raji, M.T.E. Kahn, C.N. Nyirenda, Dynamic evolving neuro-fuzzy inference system-based maximum power tracking controller for variable speed WECS, International Journal of Electrical Power & Energy Systems 181 (2026) 112105. https://doi.org/10.1016/J.IJEPES.2026.112105.

[3] F.L. Mabiala1, C.N. Nyirenda, M.T.E. Kahn, A Review of Maximum Power Point Tracking Methods for Wind Energy Conversion Systems, Southern Africa Telecommunication Networks and Applications Conference (2025) 379–388.

[4] M. Hermassi, S. Krim, Y. Kraiem, M.A. Hajjaji, M.F. Mimouni, A. Mtibaa, Wind speed estimation and maximum power point tracking using neuro-fuzzy systems for variable-speed wind generator, Wind Engineering 48 (2024) 1088–1104. https://doi.org/10.1177/0309524X241247231.

[5] J.E. Sierra-Garcia, M. Santos, Improving Wind Turbine Pitch Control by Effective Wind Neuro-Estimators, IEEE Access 9 (2021) 10413–10425. https://doi.org/10.1109/ACCESS.2021.3051063.

[6] X. Deng, J. Yang, Y. Sun, D. Song, Y. Yang, Y.H. Joo, An Effective Wind Speed Estimation Based Extended Optimal Torque Control for Maximum Wind Energy Capture, IEEE Access 8 (2020) 65959–65969. https://doi.org/10.1109/ACCESS.2020.2984654.

[7] I.M. Elzein, Y. Maamar, M.M. Mahmoud, M.I. Mosaad, S.A. Shaaban, The Utilization of a TSR-MPPT-Based Backstepping Controller and Speed Estimator Across Varying Intensities of Wind Speed Turbulence, International Journal of Robotics and Control Systems 5 (2025) 1315–1330. https://pubs2.ascee.org/index.php/IJRCS/article/view/1793 (accessed May 17, 2026).

[8] A. Ullah, S. Ullah, T.U. Rahman, I. Sami, A.U. Rahman, B. Alghamdi, J. Pan, Enhanced wind energy conversion system performance using fast smooth second-order sliding mode control with neuro-fuzzy estimation and variable-gain robust exact output differentiator, Appl. Energy 377 (2025) 124364. https://doi.org/10.1016/J.APENERGY.2024.124364.

[9] Y. Zhang, L. Zhang, Y. Liu, Implementation of Maximum Power Point Tracking Based on Variable Speed Forecasting for Wind Energy Systems, Processes 2019, Vol. 7, Page 158 7 (2019) 158. https://doi.org/10.3390/PR7030158.

[10] I. Sami, S. Ullah, N. Ullah, J.S. Ro, Sensorless fractional order composite sliding mode control design for wind generation system, ISA Trans. 111 (2021) 275–289. https://doi.org/10.1016/J.ISATRA.2020.11.001.

[11] A. Ullah, S. Ullah, D. Zheng, D. Bao, X. Pan, Intelligent chattering suppression in WECS: Neuro-adaptive smooth super-twisting control with exact differentiation for optimal power extraction, Electric Power Systems Research 258 (2026) 113027. https://doi.org/10.1016/J.EPSR.2026.113027.

[12] N.M. Le Phan, D.N. Tung, T.N. Thanh, N.T.T. Vu, ANFIS Wind Speed Estimator-Based Output Feedback Near-Optimal MPPT Control for PMSG Wind Turbine, Journal of Control, Automation and Electrical Systems 34 (2022) 588–598. https://doi.org/10.1007/S40313-022-00980-5/TABLES/2.

[13] H.H.H. Aly, A Hybrid Optimized Model of Adaptive Neuro-Fuzzy Inference System, Recurrent Kalman Filter and Neuro-Wavelet for Wind Power Forecasting Driven by DFIG, Energy 239 (2022) 122367. https://doi.org/10.1016/J.ENERGY.2021.122367.

[14] S. Kavitha, B. Chinthamani, J.D.B. C, B. Suresh Chander Kapali, Machine learning based robust control for DFIG based wind energy conversion systems, Sustainable Computing: Informatics and Systems 48 (2025) 101236. https://doi.org/10.1016/J.SUSCOM.2025.101236.

[15] M. Hermassi, S. Krim, Y. Kraiem, M.A. Hajjaji, Zynq FPGA for hardware co-simulation of Takagi-Sugeno neuro-fuzzy for MPPT algorithm incorporating sensorless wind speed estimation in grid-connected wind system, Journal of Engineering Research 13 (2025) 3266–3288. https://doi.org/10.1016/J.JER.2024.09.017.

[16] E. Tavares, G.F. Moita, A.M. Silva, eFC-Evolving Fuzzy Classifier with Incremental Clustering Algorithm Based on Samples Mean Value, Big Data and Cognitive Computing 2024, Vol. 8, Page 183 8 (2024) 183. https://doi.org/10.3390/BDCC8120183.

[17] X. Gu, J. Han, Q. Shen, P.P. Angelov, Autonomous learning for fuzzy systems: a review, Artificial Intelligence Review 2022 56:8 56 (2022) 7549–7595. https://doi.org/10.1007/s10462-022-10355-6.

[18] D. Ge, S. Member, X.-J. Zeng, A Self-Evolving Fuzzy System Which Learns Dynamic Threshold Parameter by Itself, IEEE TRANSACTIONS ON FUZZY SYSTEMS 27 (2019) 1625. https://doi.org/10.1109/TFUZZ.2018.2886154.

[19] D. Ge, X.J. Zeng, Learning data streams online — An evolving fuzzy system approach with self-learning/adaptive thresholds, Inf. Sci. (N. Y). 507 (2020) 172–184. https://doi.org/10.1016/J.INS.2019.08.036.

[20] G. Andonovski, E. Lughofer, I. Skrjanc, Evolving Fuzzy Model Identification of Nonlinear Wiener-Hammerstein Processes, IEEE Access 9 (2021) 158470–158480. https://doi.org/10.1109/ACCESS.2021.3130678.

[21] J. Pan, T. Zhao, J. Pan, · T Zhao, Self-evolving fuzzy system based inverse dynamics learning control for nonlinear systems with uncertainties, Nonlinear Dynamics 2024 113:1 113 (2024) 597–611. https://doi.org/10.1007/S11071-024-10179-9.

[22] N.K. Kasabov, Q. Song, DENFIS: Dynamic evolving neural-fuzzy inference system and its application for time-series prediction, IEEE Transactions on Fuzzy Systems 10 (2002) 144–154. https://doi.org/10.1109/91.995117.

[23] Z. Mei, T. Zhao, X. Gu, A Dynamic Evolving Fuzzy System for Streaming Data Prediction LIST OF KEY NOTATIONS AND DEFINITIONS Notation Definition s t, IEEE TRANSACTIONS ON FUZZY SYSTEMS 32 (2024). https://doi.org/10.1109/TFUZZ.2024.3395643.

[24] R.D. Baruah, P. Angelov, DEC: Dynamically evolving clustering and its application to structure identification of evolving fuzzy models, IEEE Trans. Cybern. 44 (2014) 1619–1931. https://doi.org/10.1109/TCYB.2013.2291234.

[25] J. Lee, J. Lee, S.B. Kim, Uncertainty-informed dynamic threshold for time series anomaly detection, Expert Syst. Appl. 278 (2025) 127379. https://doi.org/10.1016/J.ESWA.2025.127379.

[26] L. Hu, X. Xu, X. Miao, J. Liu, M. Han, Real-time wind power forecasting using an evolving fuzzy system based on Multivariate Gaussian and Chebyshev mapping, Appl. Energy 408 (2026) 127387. https://doi.org/10.1016/J.APENERGY.2026.127387.

[27] M.A. Khan, Q. Khan, L. Khan, I. Khan, A.A. Alahmadi, N. Ullah, Robust Differentiator-Based NeuroFuzzy Sliding Mode Control Strategies for PMSG-WECS, Energies (Basel). 15 (2022) 1–18. https://doi.org/10.3390/en15197039.

[28] F.E. Tahiri, K. Chikh, M. Khafallah, Designing a Fuzzy-PI Controller of a Stand-Alone Wind Energy Conversion System for MPPT, (2019) 1093–1106. https://doi.org/10.1007/978-3-030-11196-0_89.

[29] R. Gianto, IET Renewable Power Generation Steady-state model of DFIG-based wind power plant for load flow analysis, (2021). https://doi.org/10.1049/rpg2.12141.

[30] Y. Liao, M.A. Alarabi, S. Sünter, Academic Editors: Ke Xu ANN-Based Maximum Power Tracking for a Grid-Synchronized Wind Turbine-Driven Doubly Fed Induction Generator Fed by Matrix Converter, (2025). https://doi.org/10.3390/en18102521.

[31] S.S. Saad, M.A. Atiqi Mohd Zainuri, A. Hussain, Implementation of Maximum Power Point Tracking Techniques for PV-Wind Hybrid Energy System: A Review, Proceedings of the International Conference on Electrical Engineering and Informatics (2021). https://doi.org/10.1109/ICEEI52609.2021.9611148.

[32] M.A. Mossa, H. Echeikh, A. Iqbal, Enhanced control technique for a sensor-less wind driven doubly fed induction generator for energy conversion purpose, Energy Reports 7 (2021) 5815–5833. https://doi.org/10.1016/j.egyr.2021.08.183.

[33] M. Kamruzzaman Khan Prince, G. Student Member, M.T. Arif, A. Gargoom, S. Member, A.M. T Oo, M. Enamul Haque, Modeling, Parameter Measurement, and Control of PMSG-based Grid-connected Wind Energy Conversion System, JOURNAL OF MODERN POWER SYSTEMS AND CLEAN ENERGY 9 (2021). https://doi.org/10.35833/MPCE.2020.000601.

[34] W. Ba, Z. Gu, A novel Move-Split-Merge based Fuzzy C-Means algorithm for clustering time series, Evolving Systems 2024 15:6 15 (2024) 2273–2295. https://doi.org/10.1007/S12530-024-09610-8.

[35] F. Nasim, S. Khatoon, Ibraheem, S. Urooj, M. Shahid, A. Ali, N. Nasser, Hybrid ANFIS-PI-Based Optimization for Improved Power Conversion in DFIG Wind Turbine, Sustainability 2025, Vol. 17, 17 (2025). https://doi.org/10.3390/su17062454.

[36] A. Ahmed Chhipa, V. Kumar, R. Raj Joshi, P. Chakrabarti, M. Jasinski, A. Burgio, Z. Leonowicz, E. Jasinska, R. Soni, T. Chakrabarti, S. Reddy Salkuti, Adaptive Neuro-Fuzzy Inference System-Based Maximum Power Tracking Controller for Variable Speed WECS. Energies 2021, 14, 6275, (2021). https://doi.org/10.3390/en14196275.

[37] R. Quintal-Palomo, M. Dybkowski, Modelling and Co-Simulation of Small Wind Turbine with Permanent Magnet Synchronous Generator., Przegląd Elektrotechniczny 95 (2019) 208. https://doi.org/10.15199/48.2019.10.45.

[38] J. Pande, P. Nasikkar, A Maximum Power Point Tracking Technique for a Wind Power System Based on the Trapezoidal Rule, Energies 2023, Vol. 16, 16 (2023). https://doi.org/10.3390/en16062799.

[39] S. Li, K. Zhang, J. Li, C. Liu, On the rejection of internal and external disturbances in a wind energy conversion system with direct-driven PMSG, ISA Trans. 61 (2016) 95–103. https://doi.org/10.1016/J.ISATRA.2015.12.014.

[40] A. Bala Alhassan, T. Duc Do, The Influence of Higher-Order Disturbance Estimation on Wind Power Generation of WECS Using SMC With Sensorless Wind Speed Estimation, IEEE Access 13 (2025) 62179–62197. https://doi.org/10.1109/ACCESS.2025.3558398.

[41] K. Mehmood, S.I. Ali Shah, T. Ali Shams, M.N. Mumtaz Qadri, T.A. Khan, D. Kukulka, Flight Dynamic Characteristics of Wide-Body Aircraft with Wind Gust and Turbulence, Fluids 2023, Vol. 8, Page 320 8 (2023) 320. https://doi.org/10.3390/FLUIDS8120320.

[42] A. Dubey, A. Pal, First-passage functionals for Ornstein–Uhlenbeck process with stochastic resetting, J. Phys. A Math. Theor. 56 (2023) 435002. https://doi.org/10.1088/1751-8121/ACF748.

[43] A. Ullah, J. Pan, S. Ullah, Z. Zhang, Robust Speed Control of Permanent Magnet Synchronous Motor Drive System Using Sliding-Mode Disturbance Observer-Based Variable-Gain Fractional-Order Super-Twisting Sliding-Mode Control, Fractal and Fractional 2024, Vol. 8, Page 368 8 (2024) 368. https://doi.org/10.3390/FRACTALFRACT8070368.

[44] A. Ullah, S. Ullah, Z. Zhang, P. Jianfei, Smooth super-twisting sliding mode control design with high order super-twisting observer for speed tracking control of permanent magnet synchronous motor drive system, ISA Trans. 162 (2025) 227–242. https://doi.org/10.1016/J.ISATRA.2025.04.007.